\documentclass[journal,twoside,web]{ieeecolor}
\usepackage{generic}
\usepackage{etoolbox}
\makeatletter
\patchcmd{\thebibliography}{\section*{\color{black}}}{\section*{\color{black}References}}{}{\typeout{REFHEAD PATCH FAILED}}
\makeatother
\usepackage{cite}
\usepackage{amsmath,amssymb,amsfonts}
\usepackage{graphicx}
\usepackage{multirow}
\usepackage{booktabs}
\usepackage{textcomp}
\usepackage{cuted,float}
\usepackage[hyperfootnotes=false]{hyperref}
\hypersetup{hidelinks}
\usepackage{xurl}
\def\BibTeX{{\rm B\kern-.05em{\sc i\kern-.025em b}\kern-.08em
 T\kern-.1667em\lower.7ex\hbox{E}\kern-.125emX}}

\usepackage{microtype}
\usepackage{stfloats}
\AddToHook{para/end}{\ifnum\gluestretchorder\rightskip=0 \looseness=-1\relax\fi}

\AddToHook{env/tabular/begin}{%
  \ifdim\arraystretch pt>1pt
    \renewcommand{\arraystretch}{1}%
  \fi
  \setlength{\aboverulesep}{1.2pt}%
  \setlength{\belowrulesep}{1.2pt}%
}

\ifdefined\stripsep
\fi

\AddToHookNext{shipout/foreground}{%
  \put(0.5\paperwidth,-25pt){\makebox(0,0){\normalfont\normalcolor\scriptsize
    This work has been submitted to the IEEE for possible publication.
    Copyright may be transferred without notice, after which this version may no longer be accessible.}}}

\begin{document}
\bstctlcite{IEEEexample:BSTcontrol}
\title{MotionV2R: LLM-Assisted Clinical Report Generation from Functional Assessment Videos for Patients with Multiple Sclerosis%
\ifdefined\iflatexml\thanks{This work has been submitted to the IEEE for possible publication. Copyright may be transferred without notice, after which this version may no longer be accessible.}\fi 
\thanks{Mingrui Ma and Muyu Yang contributed equally to this work and share first authorship. (Corresponding author: Mingrui Ma.)}%
\thanks{Mingrui Ma, Muyu Yang, and Yiwen Dong are with the Department of Industrial and Enterprise Systems Engineering, University of Illinois Urbana-Champaign, 104 S. Mathews Ave., Urbana, Illinois 61801, USA (e-mail: mma36@illinois.edu; muyuy2@illinois.edu; yiwen@illinois.edu).}%
\thanks{Tiffani S. Franada is with OSF Illinois Neurological Institute, 200 East Pennsylvania Avenue, Peoria, Illinois 61603, USA (e-mail: tiffani.s.franada@osfhealthcare.org).}%
\thanks{Manuel Enrique Hernandez is with the Department of Biomedical and Translational Sciences, Carle Illinois College of Medicine, University of Illinois Urbana-Champaign, 506 South Mathews Ave, Urbana, Illinois 61801, USA (e-mail: mhernand@illinois.edu).}%
\thanks{Brynn Adamson and Sarah Wiehe are with the Department of Health Sciences, University of Colorado Colorado Springs, 1420 Austin Bluffs Pkway, Colorado Springs, Colorado 80918, USA (e-mail: badamso2@uccs.edu; swiehe@uccs.edu).}%
}

\ifdefined\iflatexml 
\author{Mingrui Ma, Muyu Yang, Sarah Wiehe, Tiffani S. Franada, Manuel Enrique Hernandez, Brynn Adamson, and Yiwen Dong}
\else 
\author{Mingrui Ma, Muyu Yang, Sarah Wiehe, Tiffani S. Franada,\linebreak Manuel Enrique Hernandez, Brynn Adamson, and Yiwen Dong
}
\IEEEaftertitletext{\vspace{-3.6\baselineskip}}
\fi
\maketitle

\begin{abstract}
Functional assessments are essential for tracking neurological conditions such as Multiple Sclerosis, where the results are typically summarized as a report with motion descriptions. Existing practice relies on manual reporting, while computerized motion capture systems remain expensive and inaccessible for daily monitoring. Recent advancements in 3D pose estimation using single-camera videos offer a reliable, scalable, and low-cost option for accessible motion analysis at local clinics and homes. However, two challenges remain: 1) \textit{imprecise patient tracking} when a clinician is required to walk alongside the patient to prevent sudden falls; 2) \textit{limited clinical interpretability} when the report contains mainly numeric values without clinical insights. To tackle these challenges, we propose \emph{MotionV2R}, a novel video-to-report framework that enables precise patient tracking and clinical evidence-grounded reporting from monocular videos. Specifically, we make 3 key advancements: 1) \textit{Identity-Guided Trajectory Separator} that accurately tracks patient trajectories despite multi-walker occlusion through spatiotemporal associations; 2) \textit{Clinical Evidence Encoder} that extracts movement from both video observations and expert demonstrations for clinical insight distillation; 3) \textit{Clinical Report Composer} that uses domain-specific references to generate a clinical report guided by specific tasks. We evaluated \emph{MotionV2R} on 22 patients (243 trials) across three standard functional assessments: the Timed 25-Foot Walk, Timed Up and Go, and Berg Balance Scale. Results show that \emph{MotionV2R} achieves 88.26\% in \textit{Micro Recall}, outperforming the Vision Language Model baseline by 56.06 percentage points. For biomedical research, \emph{MotionV2R} provides a basis for scalable, low-cost analysis of neurological conditions from routine assessment videos.
\end{abstract}

\begin{IEEEkeywords}
Clinical report generation, human motion analysis, large language models, monocular video, multiple sclerosis, pose estimation
\end{IEEEkeywords}

\section{Introduction} \label{sec1}

Functional assessments, such as the Timed 25-Foot Walk (T25FW)~\cite{T25FW}, Timed Up and Go (TUG)~\cite{podsiadlo1991timed}, and Berg Balance Scale (BBS)~\cite{berg1992validation}, are important clinical assessments that observe and analyze human movement patterns, which are essential for progressive tracking and personalized treatment of neurological conditions such as Multiple Sclerosis (MS) \cite{Quanthumanmotion, 10.3389/fnhum.2022.907565}. These performance-based tests yield concise quantitative outcomes, and clinicians often manually interpret these tests with observational gait assessments to produce interpretable reports that guide clinical decision-making and personalized interventions, which is a time-consuming and labor-intensive process. 

Existing efforts toward automated clinical report generation for functional assessments still face deployment constraints and are vulnerable to multi-person occlusion. Recent methods have focused narrowly on walking gait, relying either on clinician-assisted drafting \cite{nguyen2026oga, yin2026drgait} or on laboratory-grade motion capture \cite{motiondecipher2026manuscript}. Although large language models (LLMs) have shown promise in clinical text generation and biomechanical interpretation \cite{tanno2025collaboration, wang2025agir}, directly prompting them with raw video-derived measurements risks hallucinated findings and reports misaligned with clinical expertise.

To achieve the goal of low-cost, clinically grounded human motion report generation, we introduce \emph{MotionV2R}, which takes in monocular functional assessment videos to generate reports that describe patient movements with verifiable biomechanical evidence. To handle the identity switch problem in a multi-walker occlusion scenario, we develop an \emph{Identity-Guided Trajectory Separator}, which evaluates each candidate's pose against both the patient's segmentation mask and the trajectory established in preceding frames. To bridge the gap between quantitative joint angles and qualitative descriptions, \emph{Clinical Evidence Encoder} standardizes observable findings from expert reports and encodes patient trajectories as posture states linked to their video intervals. To generate a cohesive report with both task-specific clinical descriptions and high-level clinical summaries, \emph{Clinical Report Composer} follows a task-specific priority list developed by clinical experts (Appendix~\ref{app:clinical_focus_guide}) and retrieves movement-matched expert examples to guide the content and wording of the final report through In-Context Learning (ICL).

To rigorously evaluate \emph{MotionV2R}, we collected a real-world dataset comprising three video-recorded functional assessments (T25FW, TUG, and BBS) from individuals with multiple sclerosis at a gait analysis lab. Results show that \emph{MotionV2R} achieves 88.26\% pooled \textit{Micro Recall} and 85.53\% pooled \textit{Macro Recall}, significantly outperforming competing baselines by an average of 64.12\% and 72.31\%. Experiments suggest that both explicit posture descriptions and selected clinical examples contribute to this performance, improving \textit{Macro Recall} by 27.97\% and 27.14\%, respectively.

We summarize our contributions as follows: 1) To the best of our knowledge, \emph{MotionV2R} is the first system that generates clinically grounded functional assessment reports directly from monocular videos. 2) We design a three-stage video-to-report architecture tailored to real-world clinical settings. To enable precise patient tracking, \textit{Identity-Guided Trajectory Separator} maintains target identity using spatiotemporal association under clinician occlusion. To link clinical descriptions to visible body kinematics, \textit{Clinical Evidence Encoder} standardizes movement descriptions from expert reports and encodes patient trajectories as timestamped posture states and motion events. To enable clinically grounded report generation, \textit{Clinical Report Composer} performs time- and segment-aligned two-stage ICL. 3) We evaluate \emph{MotionV2R} through real-world experiments with 243 test trials, demonstrating its superior performance against various baselines (56.06\% improvement compared to the Vision Language Model (VLM) baseline). Ablation studies further demonstrate the effectiveness of each component in \emph{MotionV2R}.

\section{MotionV2R System Design} \label{MotionV2R System Design}
\label{sec:system_design}

In this section, we present the end-to-end design of \emph{MotionV2R}, as shown in Fig.~\ref{fig:MotionV2R_overview}, and introduce each key component in detail. Overall, \emph{MotionV2R} generates a clinical observation report from single-camera functional assessment videos by linking each motion description to its corresponding video segment.

\begin{figure*}[t]
    \centering
    \includegraphics[width=\textwidth]{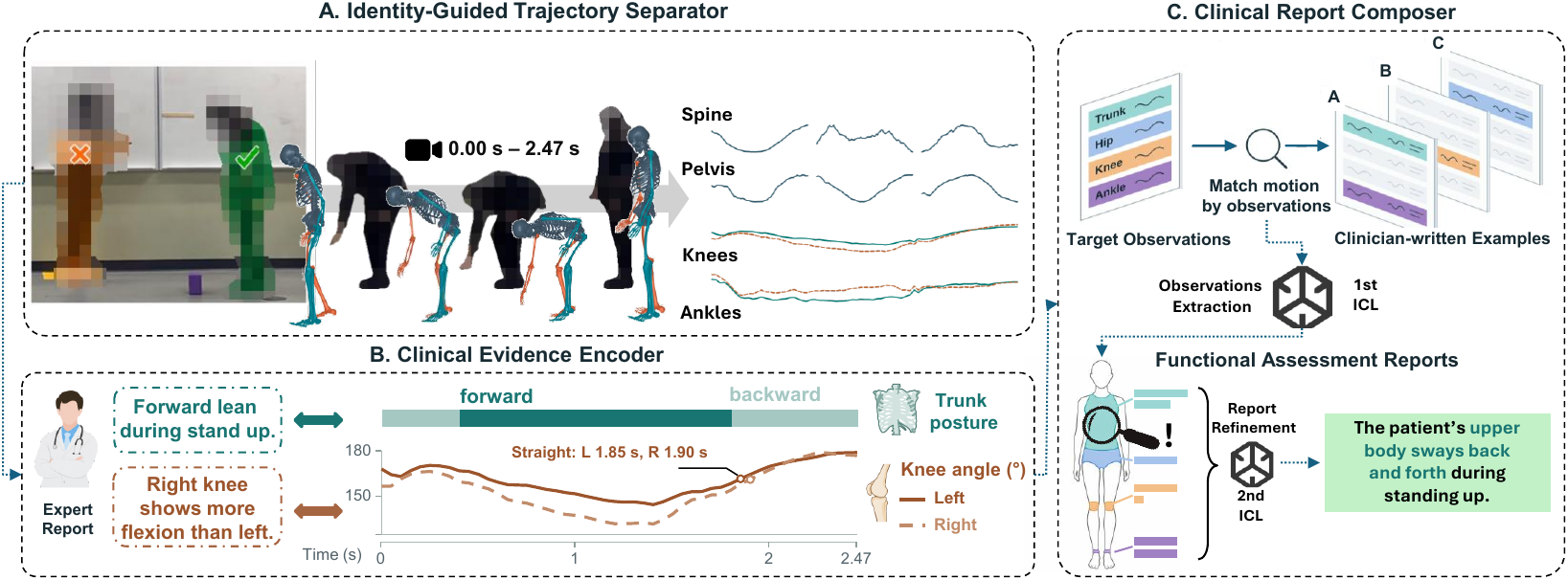}
    \caption{System pipeline of \emph{MotionV2R}. \emph{MotionV2R} consists of three modules. A) An \emph{Identity-Guided Trajectory Separator} that tracks the selected patient under occlusion from a sagittal-view video and outputs a pose sequence for 3D estimation; B) A \emph{Clinical Evidence Encoder} that encodes 3D trajectories into timestamped postures and movements paired with refined clinician-written reports; C) A \emph{Clinical Report Composer} that selects optimal demonstrations by comparing the similarity between patient observations and the movement descriptions, and generates a summary by integrating clinical insights into the context of an LLM.}
    \label{fig:MotionV2R_overview}
\end{figure*}

\begin{figure*}[t]
    \centering
    \includegraphics[width=0.9\textwidth]{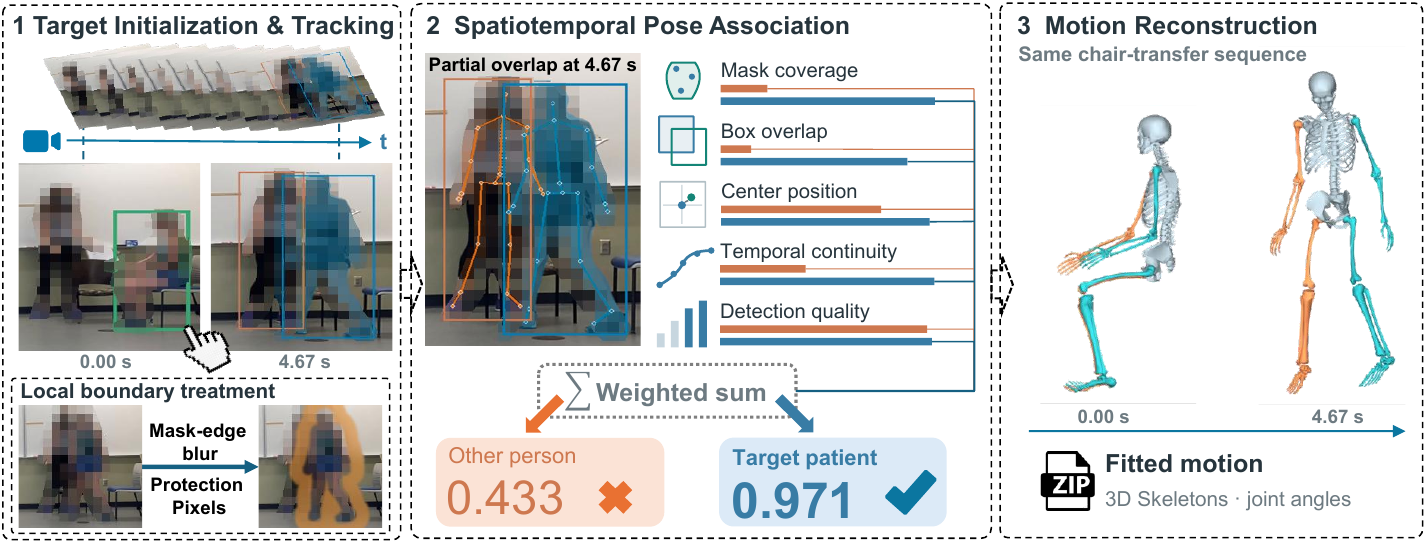}
    \caption{Target-specific trajectory isolation in multi-person scenes. The tracked segmentation mask identifies the target patient across frames; only pose candidates that spatially align with the mask and satisfy motion continuity are retained for 3D pose estimation.}
    \label{fig:trajectory_separator}
\end{figure*}

\subsection{Identity-Guided Trajectory Separator}
\label{sec:trajectory_separator}

The \emph{Identity-Guided Trajectory Separator} aims to accurately reconstruct the patient's 3D pose estimation from a biomechanical perspective when people overlap in the functional assessment video (Fig.~\ref{fig:trajectory_separator}), which can be divided into three steps: 1) \emph{Target Initialization and Tracking} that tracks the patient's outline across consecutive frames by selecting the target in the first frame of the video; 2) \emph{Spatiotemporal Pose Association} that compares the patient's and clinician's spatial and temporal information to consistently identify the patient during overlap; 3) \emph{Motion Reconstruction} that fits a 3D skeleton model to the patient and estimates the patient's joint positions and angles over time.

\subsubsection{Target Initialization and Tracking}

 To accurately track the target patient's movement in a multi-walker assessment video, \emph{Target Initialization and Tracking} starts from an initial bounding box manually specified around the target patient in the first frame, then propagates the mask using the pretrained Segment Anything Model 2 (SAM 2)~\cite{ravi2025sam2} to filter pose candidates for 3D pose estimation. The first box starts from the manual selection; subsequent boxes are inferred from previously checked boxes. We store each mask using lossless Run-Length Encoding (RLE) in the Common Objects in Context (COCO) format~\cite{lin2014coco,dollar2015cocomasks}, together with its source frame index, timestamp, and tracking status. We further blur a narrow band outside the patient's mask and leave a thin margin around the mask to preserve the edges of the patient's limbs, helping the pose estimator distinguish the patient’s limbs from a nearby clinician, as shown in the bottom-left of Fig.~\ref{fig:trajectory_separator}.

\subsubsection{Spatiotemporal Pose Association}
\label{sec:pose_association}

To ensure consistent patient tracking in the overlapping scenario, \emph{Identity-Guided Trajectory Separator} matches each detected person to the tracked patient using a multi-measurement scoring mechanism. To address the challenge of clinician keypoints falling within the patient's mask, we evaluate five measurements: mask coverage ($S_{\mathrm{mask}}$), the fraction of valid keypoints inside the mask~\cite{purkrabek2025detection}; bounding-box Intersection over Union (IoU, $S_{\mathrm{IoU}}$) between detected and target boxes~\cite{everingham2010voc}; box-center consistency ($S_{\mathrm{center}}$), center separation relative to the target-box diagonal~\cite{zhou2020tracking}; detection quality ($S_{\mathrm{quality}}$), averaging box confidence and the fraction of finite 2D keypoints~\cite{mao2022poseur}; and temporal consistency.

When spatial measurements alone cannot distinguish overlapping poses, we evaluate temporal consistency ($S_{\mathrm{temporal}}$) against the patient's most recently accepted pose from adjacent frames. To accommodate speed differences across patients and tasks while resisting jitter, we derive an adaptive displacement tolerance from recently accepted frames using the Median Absolute Deviation (MAD)~\cite{nistMad}. Scaled to $[0,1]$, $S_{\mathrm{temporal}}$ equals $1$ within this tolerance and decreases linearly to $0$ with excess displacement, penalizing identity-switch jumps.

For each detected pose $j$ in frame $t$, we combine these spatial measurements with temporal consistency ($S_{\mathrm{temporal}}$) and detection quality ($S_{\mathrm{quality}}$) to obtain the cross-frame association score:

\begin{equation}
\begin{aligned}
S_t^{(j)}={}&0.225S_{\mathrm{mask},t}^{(j)}
             +0.225S_{\mathrm{IoU},t}^{(j)}
             +0.225S_{\mathrm{center},t}^{(j)}\\
            &+0.225S_{\mathrm{temporal},t}^{(j)}
             +0.10S_{\mathrm{quality},t}^{(j)}.
\end{aligned}
\label{eq:association_score}
\end{equation}

$S_{\mathrm{mask}}$, $S_{\mathrm{IoU}}$, $S_{\mathrm{center}}$, and $S_{\mathrm{temporal}}$ indicate whether a candidate pose belongs to the selected patient. In contrast, $S_{\mathrm{quality}}$ gives weaker identity evidence because a clinician's pose can also be detected with high confidence. We therefore assign $S_{\mathrm{quality}}$ a supporting weight of $0.10$ and split the remaining $0.90$ equally among the four identity-linking terms. Weight sensitivity is evaluated in Section~\ref{sec:tracking_results}.

To prevent assigning the wrong person or an incomplete body to the patient, we leave a frame unassigned when even the best candidate is a weak match, too little of the patient is visible, or two candidates score nearly equally. Specifically, we accept the highest-scoring pose only when its score exceeds a minimum threshold and beats the second-highest by a clear margin, while the target mask stays within frame boundaries and $S_{\mathrm{mask}}$ is sufficiently high. Only accepted frames update the temporal reference and motion history, preventing error propagation.

\subsubsection{Motion Reconstruction}

To extract a consistent 3D motion trajectory grounded in biomechanics, \emph{Motion Reconstruction} fits a biomechanical skeleton model to the accepted patient keypoints using the Portable Biomechanics Laboratory method~\cite{peiffer2026portable}, which enforces anatomical constraints on noisy frame-by-frame detections. Specifically, it solves for 40 generalized coordinates to obtain continuous 3D joint angles and landmark positions over time. 

\subsection{Clinical Evidence Encoder}
\label{sec:clinical_evidence_encoder}

\begin{figure}[htbp]
    \centering
    \includegraphics[width=\columnwidth]{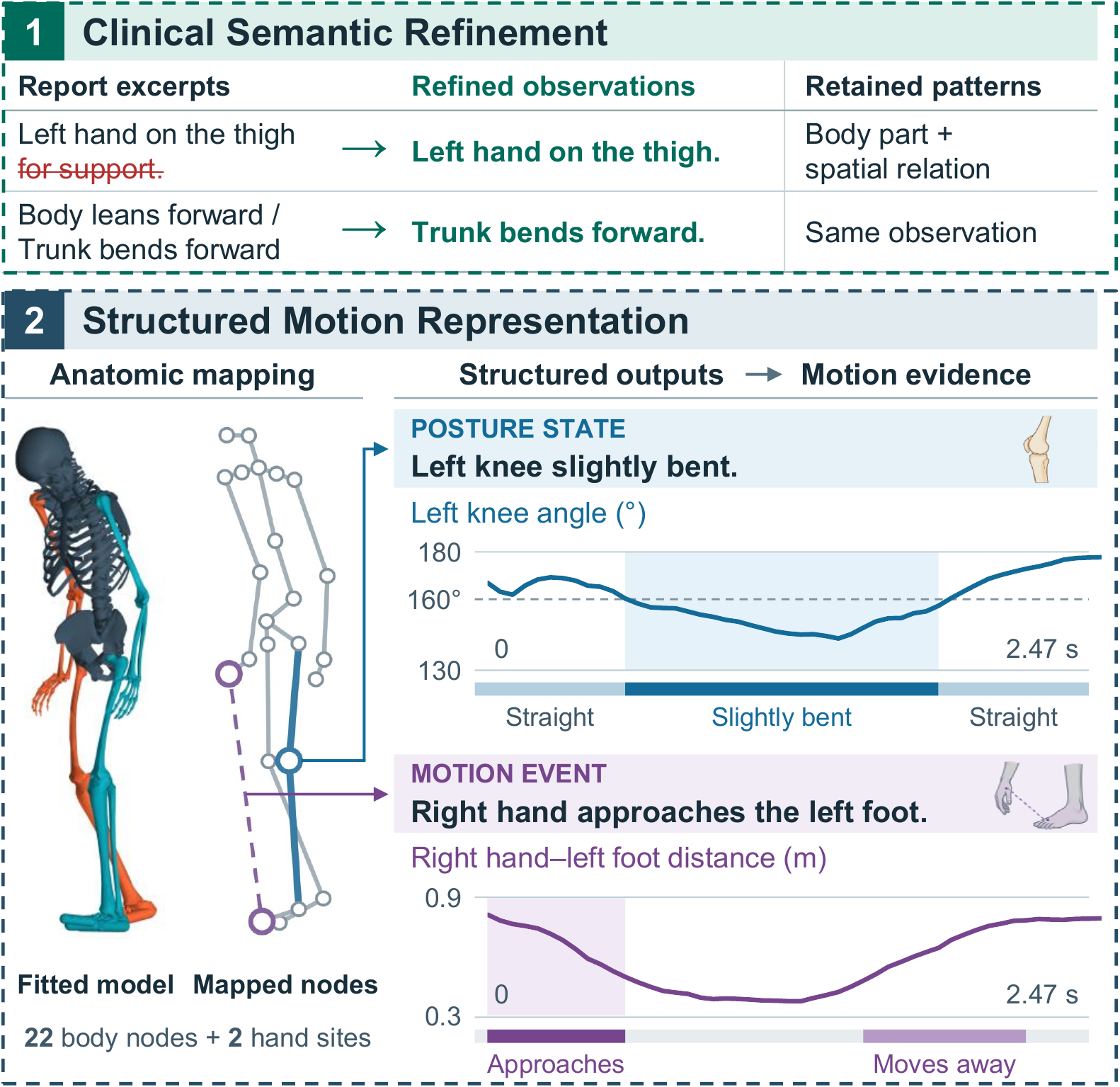}
    \caption{The \emph{Clinical Evidence Encoder} refines expert descriptions and encodes fitted motion. Knee angle illustrates a posture state; a change in hand-foot distance illustrates a motion event. Both retain their time intervals.}
    \label{fig:MotionV2R_encoder}
\end{figure}

The \emph{Clinical Evidence Encoder} aims to connect clinicians' descriptions of patient movement with the corresponding motion in the video, and consists of two parts (Fig.~\ref{fig:MotionV2R_encoder}): 1) \emph{Clinical Semantic Refinement} filters expert reports to retain descriptions of body posture and limb motion while removing subjective judgments, intent, and non-kinematic inferences. It also standardizes equivalent descriptions while preserving details such as body side, direction, and timing. 2) \emph{Structured Motion Representation} adapts MotionScript~\cite{yazdian2025motionscript} to convert the reconstructed 3D trajectories into timestamped posture states and motion events, enabling clinical observations (e.g., ``both knees remained straight'') to be verified against the patient's reconstructed motion.

\subsubsection{Clinical Semantic Refinement}

To ground raw clinical reports in measurable body kinematics, \emph{Clinical Evidence Encoder} transforms and unifies raw clinical reports into standardized movement descriptions by retaining task-relevant posture and limb findings. Since different tasks prioritize different observations, clinical experts at the University of Colorado Colorado Springs (UCCS) provided a priority list defining the most relevant observations for each functional assessment (Appendix~\ref{app:clinical_focus_guide}). We review the expert reports by task, record the frequency of different descriptions, and standardize equivalent wording while retaining the body part, side, direction, and timing of each finding.

To enhance interpretability, we reason about language-based motion descriptions and video-extracted 3D joint kinematics. \emph{Clinical Evidence Encoder} separates postural/movement descriptions from interpretations of force or intent. For example, in ``Bent forward with her left hand on her thigh for support,'' we retain the forward bend and left hand placement and remove ``for support,'' an interpretation of the hand's function because whether the hand is actively aiding balance or merely resting on the thigh cannot be inferred from video alone. We also preserve distinctions that affect matching: ``the knees remained straight'' describes a sustained posture, whereas ``the knees extended'' describes a change.

\subsubsection{Structured Motion Representation}

To convert the reconstructed 3D trajectories into posture states and motion events, we first map the biomechanical skeleton onto the 52-node topology of the Skinned Multi-Person Linear model with articulated hands (SMPL+H)~\cite{romero2017embodied}. We omit the 30 finger nodes, map the 22 body nodes anatomically, and populate hand positions from bilateral reference sites. Distinct wrist and hand nodes enable measuring hand positions relative to the knees, feet, and hips for balance evaluation.

We standardize each trajectory segment in time and space so that movement kinematics are comparable across recordings. Within each continuous interval, we align the axes and units, center positions on the pelvis, and keep the reference orientation fixed. \emph{Clinical Evidence Encoder} linearly interpolates each landmark's position using the original timestamps and stops at gaps. From the resampled trajectories, we compute knee and elbow postures from the \texttt{hip-knee-ankle} and \texttt{shoulder-elbow-wrist} angles, respectively.

To consistently describe movement during reference matching and report generation, we convert continuous measurements into posture states and motion events. We disable random measurement offsets before posture classification and compute downstream events using the original detection rules. \emph{Clinical Evidence Encoder} exports all valid posture states (configurations or spatial relationships) and motion events (changes in those relationships over time) before caption selection. Identical states at successive samples of the same continuous interval become a single record with start and end times, and each detected motion event retains its own interval.

We further link each observation to the corresponding video intervals so readers can verify when a posture occurs, how long it lasts, and whether it recurs. For example, a label such as ``left knee bend'' indicates neither how long the posture lasts nor where it can be verified; \emph{Clinical Evidence Encoder} preserves that information by linking each observation to its source intervals in the video. The record stores the landmarks, side, category, and interval in a structured representation format~\cite{motiondecipher2026manuscript}. For retrieval, we also record the fraction of the clip with valid geometry and the states at the available endpoints. For each state, we measure both its total duration and its longest uninterrupted duration as fractions of valid time.

\begin{figure*}[t]
    \centering
    \includegraphics[width=1.0\textwidth]{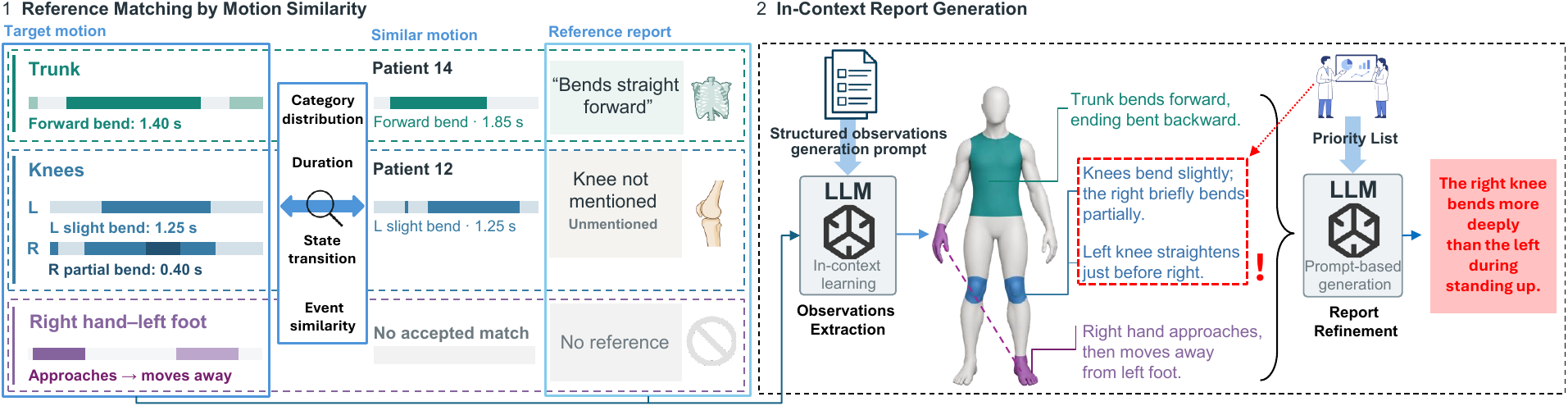}
    \caption{How the \emph{Clinical Report Composer} generates a clinical report for the object-pickup task. For each observation item, the composer identifies similar movements in the training recordings and retrieves the corresponding clinician-written descriptions when available. The LLM uses these descriptions as examples to describe the patient's own movements and summarize the most relevant findings in the final report.}
    \label{fig:report_composer}
\end{figure*}

\subsection{Clinical Report Composer}
\label{sec:report_composer}

To translate structured motion representations into clinically grounded reports that capture both fine-grained movement details and a high-level functional overview, \emph{Clinical Report Composer} generates task-specific clinical reports via ICL by retrieving clinician-written examples for each observation item independently (Fig.~\ref{fig:report_composer}). Patients performing the same task often share one movement pattern while differing in another. In this case, directly retrieving the whole report introduces conflicting examples. To tackle this challenge, \emph{Clinical Report Composer} operates in two stages:
1) \emph{Reference Matching by Motion Similarity} matches the patient's structured motion representation against paired motion-text reference data separately for each observation item, retrieving item-specific expert descriptions. 2) \emph{In-Context Report Generation} integrates the task-specific observation guide, the retrieved expert descriptions, and the patient's structured motion representation to generate a comprehensive clinical report.

\subsubsection{Reference Matching by Motion Similarity}

To identify the most relevant reference for each observation, we compare the patient's structured motion representation against recordings from other patients separately for each observation item, restricting the comparison to the relevant kinematic features. For example, left-knee comparisons use left-knee posture states and angular events, while trunk comparisons use trunk posture and neck-to-pelvis position. Recordings lacking valid joint tracking are skipped, and the remaining recordings are ranked by kinematic similarity to retrieve the closest clinician-written example.

The observation-level kinematic similarity score compares the evaluated patient $q$ against a reference candidate $r$ across four normalized metrics in $[0, 1]$, capturing both static posture occupancy and temporal dynamics: 1) \emph{Temporal distribution ($D$)}: $D = 1 - \frac{1}{2}\sum_{s} |p_s^q - p_s^r|$, comparing valid-time fractions $p_s^q$ and $p_s^r$ spent in each posture state $s$~\cite{levin2017mixing}. 2) \emph{Duration ($L$)}: the mean of $1 - |\ell_s^q - \ell_s^r|$ over shared states $s$, where $\ell_s$ is each state's longest uninterrupted interval divided by valid time~\cite{gower1971similarity}. 3) \emph{State transition ($P$)}: the mean of three terms: binary ($1/0$) matches of the start and end states, and shared posture-change directions across uninterrupted segments (e.g., straight-to-bent)~\cite{chung2019jaccard}. 4) \emph{Event similarity ($E$)}: the average of event-type Jaccard similarity with the mean agreement in count, $1 - |n_e^q - n_e^r|/(n_e^q + n_e^r)$, and median duration across shared event types $e$ ($n_e^q, n_e^r$: occurrence counts in $q,r$)~\cite{bray1957ordination}.

\emph{Clinical Report Composer} weights each component's similarity $s_k$ by its temporal coverage $c_k$ and averages equally across $k \in \{D, L, P, E\}$: \(R(q,r) = \frac{1}{|\mathcal{A} \cup \mathcal{M}|} \sum_{k \in \mathcal{A}} s_k c_k\), where $\mathcal{A}$ and $\mathcal{M}$ denote components with valid tracking in both recordings or missing in either, respectively; retaining $\mathcal{M}$ in the denominator penalizes missing evidence. Here, $s_k \in [0, 1]$ averages similarity over the item's shared valid features, and $c_k \in [0, 1]$ averages the smaller valid-time fraction between $q$ and $r$ across all features required by $k$.

A clinician may omit a movement that is visible in the recording due to its lack of clinical importance, so we verify whether a selected reference report explicitly describes the same observation before using it as a wording example. Specifically, an LLM~\cite{openai2026gpt54mini} labels the target observation in the reference report as \emph{mentioned} or \emph{unmentioned}; only \emph{mentioned} observations are kept, while the rest fall back to zero-shot generation to avoid copying omissions.

\subsubsection{In-Context Report Generation}

To align detailed movement findings with the clinical focus of each task, \emph{Clinical Report Composer} generates text with a base LLM~\cite{openai2026gpt54mini} in two sequential ICL steps: first describing each observation individually, and then combining all observations into a brief report.  

In the first step, we build a dedicated input prompt for each observation, combining the task's clinical focus with the patient's structured motion representation (Appendix~\ref{app:structured_observation_prompt}). If \emph{Reference Matching by Motion Similarity} yields a verified wording example for that item, the prompt appends the reference recording's kinematic features and clinician-written description as an in-context example; otherwise, the LLM generates the item note in a zero-shot manner~\cite{motiondecipher2026manuscript}.

To make each movement description traceable, \emph{Clinical Report Composer} preserves laterality and distinguishes sustained postures from changes. Each observation is linked to its corresponding time intervals in the patient's video for direct verification against the recorded movement. The complete structured observations from this first ICL are used to provide a more detailed description of the motion and are evaluated by the recovery of expert-recorded findings in Section~\ref{sec:report_results}.

While the first step captures details for each observation item, the second step aims to give clinicians a high-level overview of the patient's overall kinematic performance. To achieve this, we combine all item notes from the first step with the priority list (Appendix~\ref{app:clinical_focus_guide}) into a summarization prompt. Following these instructions, the LLM filters out redundant information, highlights clinically critical deviations, and synthesizes the individual notes into a concise, cohesive report.
\section{Experiments}
\label{sec:experiments}

\providecommand{\gain}[2]{%
  \begin{tabular}[t]{@{}c@{}}\textbf{#1}\\[-1pt]%
  {\scriptsize\textcolor[RGB]{0,100,0}{(#2)}}\end{tabular}}

We evaluated \emph{MotionV2R} across 243 trials from 22 patients to assess its effectiveness, component contributions, robustness, and clinical relevance. \emph{MotionV2R} consistently outperforms multiple baselines, with ablation experiments demonstrating the effectiveness of each designed component. \emph{MotionV2R} also remains robust across different LLMs and tracking weights, and achieves clinician-comparable quality in blinded expert evaluations across \textit{Correctness}, \textit{Clarity}, and \textit{Completeness}.

\subsection{Experimental Setup}
\label{sec:experimental_setup}

\textbf{Data Collection.} All data were collected in a clinical trial (Pilates+4MS: Pilates Intervention for Multiple Sclerosis; ClinicalTrials.gov: NCT06300619) approved by the UCCS Institutional Review Board (protocol No.~2022-066). All 22 recruited patients completed functional assessments before the intervention. All patients completed an informed consent document before beginning research procedures. The testing procedure consists of 4 trials of the T25FW, four trials of the TUG, and two trials of the BBS. After the first two trials of the T25FW, the first two trials of the TUG, and the first trial of the BBS, patients completed a set of questionnaires and rested for between 20 and 30 minutes. During all testing procedures, patients wore a gait belt for safety and an Empatica E4 wristband. Each task was video-recorded from a sagittal view using an iPad. A clinician was present alongside the patient for all tests to ensure safety and prevent falls. All testing measures were repeated following a 12-week Pilates intervention, and 16 patients completed the follow-up testing. Video data were prepared for analysis by timestamping the start and stop times of each individual task.

\textbf{Evaluation Dataset and Splits.} For the report-generation experiment, we select the 13 patients with no documented use of mobility aids during testing or in daily life, as assistive devices can interfere with lower-limb estimation. The evaluation dataset includes 243 patient trials across 12 BBS tasks. In each trial, we pair a video of one patient performing one task with an expert report. Eligible reports should describe at least one movement that could be evaluated from the reconstructed trajectories or explicitly state that no issue is observed.

We further divide the 13 patients into five groups. Each group serves as the test set once, with one of the remaining groups used for validation and three for training. In each round, we select reference examples only from the training groups, while the validation group is reserved for tuning comparison baselines. Across the five test groups, the expert reports contain 264 observation items across 26 observation categories.

Evaluating the \emph{Identity-Guided Trajectory Separator} requires running all three tracking configurations on each trial and annotating the patient's location in selected frames. Given these computational and annotation costs, we prioritized diversity in movement patterns over additional repetitions of the same task. We therefore randomly sampled two trials from each of the 14 BBS tasks listed in Table~\ref{tab:focus_bbs} with a total of 9,234 frames (308.11~s).

\textbf{Evaluation Metrics.} \textit{\textbf{1. Clinical reporting.}} To evaluate the clinical completeness of the generated reports, the Recall rate measures the proportion of expert-recorded observations recovered in the generated reports. \textit{Micro Recall} pools observations across all categories of posture and movement ($\mathcal C$). Let $N_c$ denote the number of expert-recorded observations in category $c$, and $M_c$ denote the matched number. To prevent those categories with rare observations from skewing the unweighted average, \textit{Macro Recall} averages per-category Recall~\cite{sokolova2009systematic} over the subset $\mathcal{C}_*\subseteq\mathcal{C}$ of eligible categories. We also compute both metrics after combining predictions across all five test groups in Table~\ref{tab:report_results}, yielding pooled \textit{Micro Recall} (\(R_{\mathrm{micro}} = \frac{\sum_{c\in\mathcal{C}} M_c}{\sum_{c\in\mathcal{C}} N_c}\)) and pooled \textit{Macro Recall} (\(R_{\mathrm{macro}} = \frac{1}{|\mathcal{C}_{*}|} \sum_{c\in\mathcal{C}_{*}}\frac{M_c}{N_c}\)).

For each trial, we use the expert-recorded observations as ground truth and determine the number of matched observations $M_c$ using fixed semantic matching rules. After de-duplication, each generated observation can match at most one observation in the expert report, and vice versa. For robust comparison, we accept equivalent wording, including differences in degree or temporal phrasing, but reject explicit contradictions in terms of laterality, direction, and negation. Additional observations absent from the expert report are filtered out from the calculation process.

\textit{\textbf{2. Patient tracking.}} Reliable tracking requires both correct target identification and smooth reconstructed motion, so we use \textit{Identity Agreement}~\cite{ristani2016idf1} and \textit{Motion Jitter}~\cite{yi2022pip} to assess whether tracking follows the selected individual and produces temporally smooth trajectories. For \textit{Identity Agreement}, we compute the \textit{Identification F1} score (IDF1)~\cite{ristani2016idf1} at an IoU threshold of 0.5 on frames with annotated person boxes~\cite{everingham2010voc}. \textit{Motion Jitter} is the mean magnitude of the third temporal finite difference in the positions of 15 body segment origins~\cite{yi2022pip}. We use the original sampling times without additional smoothing, average jitter within each trial, and weight trials equally.

\textbf{Baselines.} We compare \emph{MotionV2R} against five classifiers trained to predict the binary presence of each observation category: Logistic Regression (LR), Multilayer Perceptron (MLP), and TabPFN~\cite{hollmann2023tabpfn} trained on a statistical summary of the motion sequences; a Gated Recurrent Unit (GRU)~\cite{cho2014gru} trained directly on the sequences; and an LR classifier trained on frozen sequence embeddings from MOMENT~\cite{goswami2024moment}.

We also evaluate two generative baselines. The \emph{LLM Baseline} receives numerical 3D motion sequences directly, whereas the \emph{VLM Baseline} receives five uniformly sampled frames per second, each annotated with a timestamp and a marker identifying the target patient. All individuals appearing in the VLM frames are pixelated for privacy.

\textbf{Implementation Settings.} We select GPT-5.4 mini~\cite{openai2026gpt54mini} with low reasoning effort for \emph{MotionV2R} to balance recall and computational efficiency (Section~\ref{Sec: RobustLLM}). Both LLM and VLM baselines use GPT-6 Astra with high reasoning effort to examine whether a more capable model can achieve comparable performance directly from motion sequences or video frames. All three methods follow the same output constraints, with one sentence per reported observation, at most ten words per sentence, and no overall word limit.

\subsection{Recovery of Expert-Reported Observations}
\label{sec:report_results}

\emph{MotionV2R} recovers 233 of 264 expert-recorded observations across 243 trials, achieving 88.26\% pooled \textit{Micro Recall} and 85.53\% pooled \textit{Macro Recall} (Table~\ref{tab:report_results}). Among the comparison baselines, GRU achieves the highest pooled \textit{Micro Recall} (33.33\%), while VLM achieves the highest pooled \textit{Macro Recall} (24.70\%). However, there is still a substantial performance gap between \emph{MotionV2R} and the comparison baselines, demonstrating the accuracy of reports generated by \emph{MotionV2R}. 

\begin{table}[htpb]
\centering
\footnotesize
\setlength{\tabcolsep}{3.5pt}
\renewcommand{\arraystretch}{1.08}
\caption{Report-generation results pooled over 243 trials across five patient-grouped folds. \textit{Macro Recall} covers 19 eligible categories. Parenthesized values show gains over the best baseline}
\label{tab:report_results}
\begin{tabular}{@{}lccc@{}}
\toprule
Method & Matched &
\begin{tabular}[b]{@{}c@{}}Pooled \textit{Micro}\\Recall (\%)\end{tabular} &
\begin{tabular}[b]{@{}c@{}}Pooled \textit{Macro}\\Recall (\%)\end{tabular} \\
\midrule
LR & 54/264 & 20.45 & 8.06 \\
GRU & 88/264 & 33.33 & 16.03 \\
MLP & 86/264 & 32.58 & 18.51 \\
TabPFN & 46/264 & 17.42 & 6.66 \\
MOMENT & 55/264 & 20.83 & 7.60 \\
LLM Baseline & 32/264 & 12.12 & 10.97 \\
VLM Baseline & 85/264 & 32.20 & 24.70 \\
\textbf{\emph{MotionV2R}} &
\gain{233/264}{$+145$} &
\gain{88.26}{$+54.93\%$} &
\gain{85.53}{$+60.83\%$} \\
\bottomrule
\end{tabular}
\end{table}

\begin{table*}[htbp]
\centering
\footnotesize
\caption{Trial allocation and primary-system results by fold}
\label{tab:fold_results}
\begin{tabular}{cccccccc}
\toprule
Fold & Train & Validation & Test & Matched & \textit{Micro Recall} (\%) & \textit{Macro Recall} (\%) & Macro categories \\
\midrule
1 & 150 & 46 & 47 & 37/45 & 82.22 & 86.67 & 5 \\
2 & 147 & 47 & 49 & 31/35 & 88.57 & 100.00 & 3 \\
3 & 145 & 52 & 46 & 59/69 & 85.51 & 89.58 & 3 \\
4 & 142 & 49 & 52 & 56/62 & 90.32 & 87.38 & 8 \\
5 & 145 & 49 & 49 & 50/53 & 94.34 & 97.22 & 6 \\
\bottomrule
\end{tabular}
\end{table*}

\emph{MotionV2R} further demonstrates consistent performance in all five folds, exceeding 80\% on both Recall measures (Table~\ref{tab:fold_results}). The means and standard deviations across five folds are $88.19\pm4.62$\% for \textit{Micro Recall} and $92.17\pm6.06$\% for \textit{Macro Recall}.

\subsection{Target Tracking and Motion Continuity} \label{sec:tracking_results}

\begin{table}[htbp]
\centering
\footnotesize
\setlength{\tabcolsep}{4pt}
\renewcommand{\arraystretch}{1.08}
\caption{Identity agreement and motion continuity. IDF1 uses annotated reference frames. \textit{Motion Jitter} is reported in $\mathrm{m\,s^{-3}}$ (lower is smoother)}
\label{tab:tracking_results}
\begin{tabular}{@{}lcc@{}}
\toprule
Configuration & IDF1 (\%) & \textit{Motion Jitter} \\
\midrule
Mask-only association & 96.45 & 2477.36 \\
Spatial association & 98.04 & 1400.23 \\
\textbf{\emph{MotionV2R}} &
\gain{100.00}{$+1.96\%$} &
\gain{1334.48}{$-65.75$} \\
\bottomrule
\end{tabular}
\end{table}

To examine whether the additional spatial measurements and local blurring outside the target mask improve patient identification, we compare two tracking configurations, Mask-only association and Spatial association, with \emph{MotionV2R} on the same 28 trials (Section~\ref{sec:pose_association}). The Mask-only association configuration scores each detected person by the IoU between the target patient's tracking mask and the filled rectangle of the person's bounding box. The Spatial association configuration combines this score with the box IoU and center proximity between each detected person and the patient. 

Compared with other configurations, \emph{MotionV2R} improves IDF1 from $98.04\%$ to $100.00\%$ across the annotated frames and reduces overall mean \textit{Motion Jitter} by $4.70\%$ (Table~\ref{tab:tracking_results}). The result shows that \emph{MotionV2R} tracks the selected patient more consistently and produces smoother 3D trajectories than the other two configurations.

To examine how different weight combinations of the cross-frame association scores in Eq.~\eqref{eq:association_score} affect patient tracking, we vary one of the five weights at a time while proportionally rescaling the remaining four. Calibration IDF1 remains at $100\%$ across most tested configurations and declines only when temporal consistency ($S_{\mathrm{temporal}}$) or detection quality ($S_{\mathrm{quality}}$) receives nearly all the weight.

\subsection{Ablation Experiments}
\label{sec:ablation_results}

\begin{table}[htbp]
\centering
\footnotesize
\setlength{\tabcolsep}{3.5pt}
\renewcommand{\arraystretch}{1.08}
\caption{Report-generation variants on fold~1 (47 trials, 45 observations). Parenthesized values show gains over the best ablated variant (percentage points for Recall)}
\label{tab:ablation_results}
\begin{tabular}{@{}lccc@{}}
\toprule
Configuration & Matched &
\begin{tabular}[b]{@{}c@{}}\textit{Micro}\\Recall (\%)\end{tabular} &
\begin{tabular}[b]{@{}c@{}}\textit{Macro}\\Recall (\%)\end{tabular} \\
\midrule
\textbf{\emph{MotionV2R}} &
\gain{37/45}{$+7$} &
\gain{82.22}{$+15.56\%$} &
\gain{86.67}{$+16.96\%$} \\
w/o posture descriptions & 30/45 & 66.67 & 58.70 \\
w/o clinical references & 26/45 & 57.78 & 59.53 \\
Random clinical references & 30/45 & 66.67 & 69.71 \\
\bottomrule
\end{tabular}
\end{table}

To verify the effectiveness of the designed components in \emph{MotionV2R} for report generation, we conduct ablation experiments. Specifically,  we tested three ablation settings: 1) w/o posture description, where we remove posture states but retain motion events and continuous geometry; 2) w/o clinical references, where we remove all reference examples; and 3) Random clinical references, where we replace each matched reference with a randomly selected training example from the same task, leaving unmatched items without a reference.

As shown in Table~\ref{tab:ablation_results}, \emph{MotionV2R} exhibits varying degrees of performance degradation when different components are removed. Using motion similarity to select references recovers 37 of the 45 expert-recorded observations and achieves 86.67\% \textit{Macro Recall}. Replacing matched references with random clinical references reduces recovered observations to 30 and decreases \textit{Macro Recall} to 69.71\%, a drop of 16.96 percentage points.

\subsection{Robustness to Different LLMs} \label{Sec: RobustLLM}

We examine how the choice of LLM affects Recall rate and extraction time in \emph{MotionV2R}. We randomly select 20 BBS trials from the 243-trial evaluation cohort, with four trials from each test fold.  All comparative methods receive the same motion evidence, fold-specific reference examples, extraction instructions, and output schema. We evaluate their first-stage ICL output using the same evaluation procedure as in Section~\ref{sec:report_results}. The comparison therefore reflects both
model and execution-environment differences.

\begin{table}[htbp]
\centering
\footnotesize
\setlength{\tabcolsep}{3.5pt}
\renewcommand{\arraystretch}{1.08}
\caption{LLM robustness of \emph{MotionV2R}}
\label{tab:llm_rob}
\begin{tabular}{@{}lcccc@{}}
\toprule
Model & Matched &
\begin{tabular}[b]{@{}c@{}}\textit{Micro}\\Recall (\%)\end{tabular} &
\begin{tabular}[b]{@{}c@{}}\textit{Macro}\\Recall (\%)\end{tabular} &
\begin{tabular}[b]{@{}c@{}}Time\\(s)\end{tabular} \\
\midrule
GPT-5.4 mini & 22/28 & 78.57 & 73.33 & 22 \\
GPT-5.4 & 21/28 & 75.00 & 72.00 & 76 \\
GPT-5.6 Sol & 21/28 & 75.00 & 66.67 & 253 \\
GPT-6 Astra & 22/28 & 78.57 & 66.67 & 315 \\
\bottomrule
\end{tabular}
\end{table}

Table~\ref{tab:llm_rob} shows limited variation in both \textit{Micro Recall} and \textit{Macro Recall} across the tested LLMs. GPT-5.4 mini matches the
highest \textit{Micro Recall}, achieves the highest \textit{Macro Recall},
and has the shortest observed extraction time.
Larger models provide no improvement in Recall rate on this subset. Because GPT-5.4 mini also has the lowest estimated API-equivalent cost, these results support retaining it as the default LLM for \emph{MotionV2R}.

\subsection{Clinical Expert Evaluation}

The clinical expert evaluation aims to assess the quality of reports generated by \emph{MotionV2R} from a clinical perspective. Although the previous analysis quantifies how well the generated reports recover observations documented in the clinical reports, a generated report may also contain relevant findings that the clinician did not document. We therefore asked a clinical expert to score both the \emph{MotionV2R} reports summarized by the second ICL step and the clinician-written reports (ground truth) through a blinded review. 

The clinical expert rates each report on a five-point scale (1-5): 1) \textit{Correctness}: From 1 (major inaccuracies) to 5 (accurate). 2) \textit{Clarity}: From 1 (very difficult to understand) to 5 (clear and easy to understand). 3) \textit{Completeness}: From 1 (most important concerns omitted) to 5 (important concerns covered).

For the clinical expert evaluation, we randomly sample 10 trials (eight BBS trials covering four tasks, one T25FW trial, and one TUG trial) across all three assessment protocols in the cohort, applying the same retrieval and prompting pipeline. For each trial, the expert views the video and evaluates the two reports with their sources blinded. Fig.~\ref{fig:expert_scores} summarizes the ratings across all 10 trials.

\begin{figure}[t]
    \centering
    \includegraphics[width=\columnwidth]{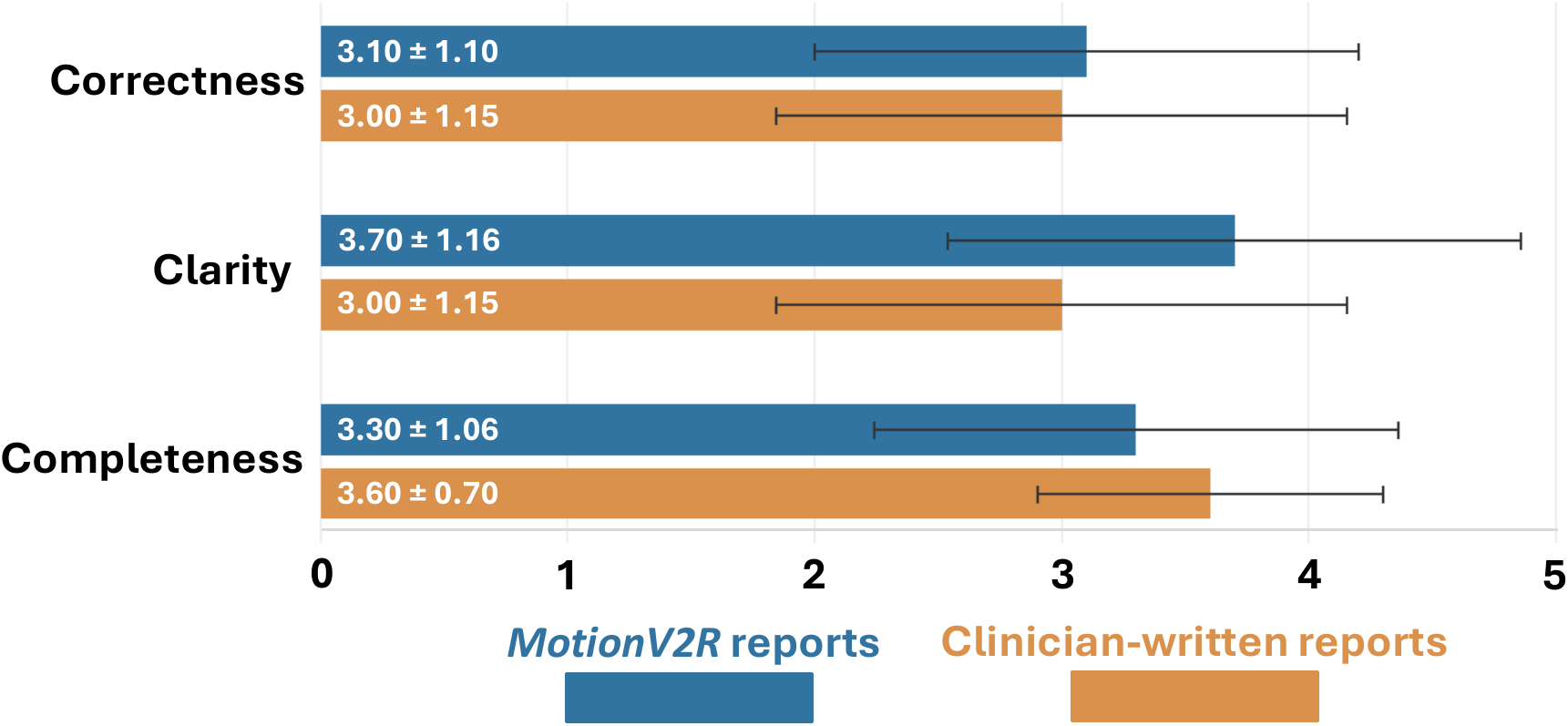}
    \caption{Comparison results of \emph{MotionV2R} reports (blue) and clinician-written reports (orange). \emph{MotionV2R} performs comparably to clinician-written reports in terms of \textit{Correctness}, \textit{Clarity}, and \textit{Completeness}.}
    \label{fig:expert_scores}
\end{figure}

The results indicate that \emph{MotionV2R} can produce reports comparable in quality to those written by experts. \emph{MotionV2R} receives its highest mean score for \textit{Clarity} ($3.70 \pm 1.16$). The two report sources receive similar mean scores for \textit{Correctness}. For \textit{Completeness}, the clinician-written reports receive a higher mean score ($3.60 \pm 0.70$) than \emph{MotionV2R} ($3.30 \pm 1.06$). Across the ten trials, the higher \textit{Clarity} score indicates that the clinician found the movement descriptions in \emph{MotionV2R}'s generated reports easier to follow. The similar \textit{Correctness} scores suggest that the reviewer judged both sources comparably accurate in describing the visible movements. The lower \textit{Completeness} score suggests \emph{MotionV2R} sometimes omits details that the clinician recorded about how the patient performs the task.

The expert's feedback illustrates the practical value of \emph{MotionV2R} in clinical assessment. In a single-leg stance trial, \emph{MotionV2R} characterizes sway along the lateral and fore-aft directions, whereas the clinical report describes increased sway and identifies the left leg as the stance leg. The expert gave \emph{MotionV2R} a \textit{Clarity} score of 5, compared with 3 for the clinical report, and noted that identifying the stance leg would make the generated description more complete.

\section{Discussion}
\label{sec:discussion}

\emph{MotionV2R} demonstrates strong performance in clinical observation report generation from monocular human motion video. It achieves 88.26\% pooled \textit{Micro Recall} and 85.53\% pooled \textit{Macro Recall} on 243 trials, outperforming all evaluated classifiers and direct LLM baselines. The system also achieves 100\% \textit{IDF1} on the 102 annotated frames and the lowest \textit{Motion Jitter} among the evaluated tracking configurations. These results highlight its potential to support real-life clinical assessment. 

Despite promising results, several limitations remain to be addressed in future work. First, the current framework characterizes motion within isolated trials and does not yet support longitudinal tracking to compare gait changes before and after clinical interventions. Second, its generalizability has yet to be validated on larger-scale clinical datasets with multiple neurological disorders. 

To address the limitations above, future work will extend \emph{MotionV2R} to compare clinical kinematic assessments across different stages of rehabilitation. We will evaluate the system on larger real-world clinical datasets spanning more tasks and video recording conditions. We will also improve the personalization of clinical reporting by translating motion evidence into more precise and selective descriptions of movement magnitude and timing.
\section{Related Work} \label{sec: related work}

\textbf{Monocular Video-Based Gait Analysis.} Recent markerless frameworks reconstruct 3D joint trajectories and spatiotemporal gait parameters directly from monocular videos to enable scalable gait assessment~\cite{kim2025assessment, peiffer2026portable}. Meanwhile, multi-person pose estimation and tracking methods leverage temporal continuity and pose-mask consistency to handle inter-person occlusion in general scenes~\cite{lal2025stride, purkrabek2025detection}. However, existing methods typically assume a spatially isolated patient~\cite{liu2026visionmd, kim2025assessment}, whereas general multi-person trackers suffer from identity switches and output only numerical trajectories. 

\textbf{LLM-Assisted Biomechanical Interpretation.} Recent research has begun integrating LLMs with wearable sensors and movement trajectories to interpret physiological and behavioral time-series signals \cite{zhang2025sensorlm}. BiomechGPT \cite{yang2025biomechgpt} and BioGait-VLM \cite{chen2026biogait} tokenize motion sequences to classify gait impairments. Similarly, recent studies prompt LLMs with 3D kinematics and kinetics to generate clinical interpretations \cite{motiondecipher2026manuscript}. However, these systems either depend on high-fidelity force-plate kinetics \cite{motiondecipher2026manuscript} or produce scalar estimates without fine-grained temporal boundaries.

\textbf{Clinically Grounded Report Generation.} Automated clinical report generation leverages domain-specific prompting and multimodal alignment to synthesize medical evidence into standardized narratives \cite{tanno2025collaboration}. OGA-AID \cite{nguyen2026oga} and DrGait \cite{yin2026drgait} assist clinicians in drafting observational gait summaries, while MotionDecipher \cite{motiondecipher2026manuscript} uses retrieval-augmented ICL to generate reports from kinematics and kinetics gait signals. Nevertheless, no existing framework generates clinically grounded gait reports directly from monocular assessment videos.

\section{Conclusion}
\label{sec:conclusion}

We present \emph{MotionV2R}, a pioneering framework that enables precise patient tracking and clinical evidence-grounded reporting from monocular videos. To tackle the challenge of patient-clinician overlap and promote clinically interpretable report generation, we jointly design and integrate three core components (\emph{Identity-guided Trajectory Separator}, \emph{Clinical Evidence Encoder}, and \emph{Clinical Report Composer}). Results show that  \emph{MotionV2R} outperforms baselines in quantitative metrics (a 56.06\% improvement over the VLM baseline in \textit{Micro Recall}). Ultimately, \emph{MotionV2R} enables accessible functional assessments in both clinical and home settings, establishing the basis for scalable tracking of neurological conditions with verifiable clinical decision support.

\appendices
\begingroup
\setlength{\tabcolsep}{3.5pt}
\renewcommand{\arraystretch}{1.02}
\setlength{\aboverulesep}{1.2pt}
\setlength{\belowrulesep}{1.2pt}
\setlength{\abovecaptionskip}{2.5pt}
\setlength{\belowcaptionskip}{2pt}

\newcommand{\focuscell}{\raggedright\rightskip=0pt plus 2em\relax}
\newcommand{\focusrow}[3]{%
  \focuscell #1 & \focuscell #2 & \focuscell #3\tabularnewline}

\section{Clinical Focus Guide and\texorpdfstring{\\}{} Observation Generation Prompt}
\label{app:clinical_materials}

\subsection{Priority List}
\label{app:clinical_focus_guide}

Clinical experts at UCCS assign each observation a reporting priority: \emph{essential} (3, main assessment focus), \emph{important} (2, included when notable), or \emph{supplementary} (1, lower-priority context). Tables~\ref{tab:focus_bbs} and~\ref{tab:focus_walk_tug} provide details on the three functional assessments.

\begin{table*}[htbp]
\caption{Clinical reporting priorities for the Berg Balance Scale tasks}
\label{tab:focus_bbs}
\centering\footnotesize
\begin{tabular}{@{}p{.20\textwidth}p{.39\textwidth}p{.37\textwidth}@{}}
\toprule
\focusrow{\textbf{Task}}{\textbf{Essential (3)}}{\textbf{Important (2)}}
\midrule
\focusrow{1. Sit to stand}
  {Forward lean to initiate standing, weight symmetry between legs}
  {Scooting forward to avoid pushing off the chair with the backs of the legs, whether one foot is ahead of the other, hand use}
\addlinespace[0.8pt]
\focusrow{2. Standing unsupported}
  {One foot ahead of the other, knee hyperextension, assistive device use}
  {Anterior or posterior pelvic tilt, trunk posture (excessive lumbar lordosis or thoracic kyphosis)}
\addlinespace[0.8pt]
\focusrow{3. Sitting unsupported}
  {Anterior or posterior pelvic tilt, trunk posture (excessive lumbar lordosis or thoracic kyphosis)}
  {Arm support}
\addlinespace[0.8pt]
\focusrow{4. Stand to sit}
  {Weight symmetry between legs, forward trunk lean to control descent}
  {Lateral trunk lean, arm use to control descent}
\addlinespace[0.8pt]
\focusrow{5. Transfers}
  {Weight symmetry when pivoting or taking steps, forward trunk lean when rising or sitting}
  {Foot placement when pivoting or taking steps, arm use}
\addlinespace[0.8pt]
\focusrow{6. Standing with eyes closed}
  {Base-of-support width and foot placement (including degree of toe-in or toe-out), knee hyperextension or flexion}
  {Weight symmetry between legs, trunk and pelvic position}
\addlinespace[0.8pt]
\focusrow{7. Standing with feet together}
  {Knee hyperextension or flexion, weight symmetry between legs}
  {Degree of toe-in or toe-out, trunk and pelvic position}
\addlinespace[0.8pt]
\focusrow{8. Forward reach in standing}
  {Weight symmetry between legs, forward trunk shift during reach}
  {Foot position, knee hyperextension or flexion}
\addlinespace[0.8pt]
\focusrow{9. Standing object pickup}
  {Weight symmetry between legs, controlled forward trunk shift}
  {Hand use, knee and foot positions while bending}
\addlinespace[0.8pt]
\focusrow{10. Turning to look behind}
  {Weight symmetry between legs, trunk rotation with weight shift}
  {Knee hyperextension or flexion while standing, neck rotation}
\addlinespace[0.8pt]
\focusrow{11. Turning $360^\circ$}
  {Weight shift while stepping, number of steps in each direction, trunk position during the turn}
  {Weight symmetry between legs, shuffling vs.\ lifting the feet, knee position while stepping}
\addlinespace[0.8pt]
\focusrow{12. Alternating feet on a step}
  {Weight shift when stepping up, hip height (Trendelenburg sign)}
  {Trunk position while stepping, stance knee hyperextension or flexion}
\addlinespace[0.8pt]
\focusrow{13. Standing with one foot in front}
  {Which foot bears more weight}
  {Arm position, pelvic and trunk position, toe-in or toe-out}
\addlinespace[0.8pt]
\focusrow{14. Standing on one leg}
  {Knee hyperextension, hip height (Trendelenburg sign)}
  {Trunk position (lateral lean or forward/backward weight shift), arm use}
\bottomrule
\end{tabular}
\par\vspace{2pt}
\begin{minipage}{0.96\textwidth}\raggedright\footnotesize
\emph{Supplementary (1):} Task~6: arm and hand position; Task~13: hip height. No other BBS task was assigned a supplementary item.
\end{minipage}
\end{table*}

\begin{table*}[htbp]
\caption{Clinical reporting priorities for the T25FW and TUG}
\label{tab:focus_walk_tug}
\centering\footnotesize
\begin{tabular}{@{}p{.18\textwidth}p{.45\textwidth}p{.33\textwidth}@{}}
\toprule
\focusrow{\textbf{Movement phase}}{\textbf{Essential (3)}}{\textbf{Important (2)}}
\midrule
\multicolumn{3}{@{}l}{\textit{T25FW and TUG}} \\
\focusrow{Across the gait cycle}
  {Assistive device use, base-of-support width and variability}
  {Step-length symmetry, arm-swing symmetry, excessive anterior or posterior tilt, toe-in or toe-out}
\addlinespace[0.8pt]
\focusrow{Initial contact and stance}
  {Heel contact at initial contact, pelvic/hip stability in stance (Trendelenburg sign), knee hyperextension in stance, tibial advancement in midstance (ankle dorsiflexion before push-off), hip extension in terminal stance}
  {Eccentric control from heel contact to foot flat}
\addlinespace[0.8pt]
\focusrow{Push-off and swing}
  {Rapid plantarflexion at push-off, foot clearance in swing}
  {Steppage gait (excessive hip flexion in pre-swing), trunk lean (forward or lateral) or rotation in swing}
\midrule
\multicolumn{3}{@{}l}{\textit{Additional TUG observations}} \\
\focusrow{Rising and initiating gait}
  {Arm use, forward trunk lean, base-of-support width and variability, staggered foot placement, full hip and knee extension without knee hyperextension, slow transition from standing to the first step}
  {Weight symmetry during the sit-to-stand transfer}
\addlinespace[0.8pt]
\focusrow{Transfers and stance}
  {---}
  {Smoothness and continuity of the sit/stand transition, overall trunk position in stance}
\addlinespace[0.8pt]
\focusrow{Turning $180^\circ$}
  {Shuffling vs.\ clearing the feet}
  {Trunk stability (lateral lean, forward flexion or rotation), foot placement, number of steps}
\addlinespace[0.8pt]
\focusrow{Returning to sitting}
  {Arm use}
  {Forward trunk lean, controlled descent}
\bottomrule
\end{tabular}
\par\vspace{2pt}
\begin{minipage}{0.96\textwidth}\raggedright\footnotesize
\emph{Supplementary (1):} Initial contact and stance: controlled knee flexion during loading response, trunk lean (forward or lateral) or rotation in stance. No other phase was assigned a supplementary item.
\end{minipage}
\end{table*}
\endgroup

\subsection{First-Stage Observation Generation Prompt}
\label{app:structured_observation_prompt}

\noindent\textit{Shared prompt instructions.}
\begin{list}{}{%
  \setlength{\leftmargin}{0.8em}%
  \setlength{\rightmargin}{0.2em}%
  \setlength{\topsep}{2pt}%
  \setlength{\parsep}{1pt}%
  \setlength{\partopsep}{0pt}%
}
\item\relax\footnotesize
``Write an objective English movement report from TARGET evidence only. Training motion/report pairs are separate examples of expression, never facts about this patient. Each final sentence has at most ten English words and describes one distinct movement, posture, or its chronological evolution. There is no observation count limit or total word cap.''

``Read the TARGET card for each property before making a finding. Cite only the allowed TARGET evidence IDs for that property.''
\end{list}

\noindent\textit{Task-specific inputs.}
For the 12 evaluated BBS tasks (items 1 and 4-14), common inputs included trunk orientation, knee posture/movement, and relative foot positions. Examples of additional properties per task:
\textbf{1 (Sit to stand):} elbow angle, hand height vs.\ hip, hand--knee/ankle distance;
\textbf{4 (Stand to sit):} elbow angle, hand--trunk position, bilateral foot motion;
\textbf{5 (Transfers):} knee-to-knee distance, relative foot height, trunk/pelvic motion vs.\ feet;
\textbf{6 (Eyes closed):} trunk/pelvic motion vs.\ feet, bilateral foot motion;
\textbf{7 (Feet together):} hand height vs.\ shoulder, upper-arm orientation, trunk/pelvic motion vs.\ feet;
\textbf{8 (Forward reach):} hand--trunk/shoulder position, upper-arm orientation, bilateral foot motion;
\textbf{9 (Object pickup):} same-side hand--knee/ankle distance, elbow angle, foot height vs.\ hip;
\textbf{10 (Turn to look behind):} relative front-to-back shoulder position, trunk/pelvic motion vs.\ feet;
\textbf{11 (Turn $360^\circ$):} relative shoulder position, bilateral foot motion, relative foot height;
\textbf{12 (Alternating feet on step):} foot--hip position, bilateral foot motion, upper-arm orientation;
\textbf{13 (One foot in front):} hand--shoulder position, upper-arm orientation, bilateral foot motion;
\textbf{14 (One leg):} upper-limb configuration, knee-to-knee distance, hip--knee vertical alignment.

\bibliographystyle{IEEEtran}
\bibliography{reference}

\end{document}